\documentclass[letterpaper, 10 pt, conference]{ieeeconf}

\IEEEoverridecommandlockouts

\usepackage{cite}
\usepackage{amsmath,amssymb,amsfonts}
\usepackage{algorithmic}
\usepackage{graphicx}
\usepackage{textcomp}
\usepackage{xcolor}
\usepackage{colortbl}
\usepackage{mathtools}
\usepackage{multirow}
\usepackage{caption}
\usepackage{xcolor}
\usepackage{booktabs}
\usepackage{microtype}

\usepackage[normalem]{ulem}

\newcommand{\name}{mmGrasp}

\newenvironment{IEEEkeywords}{\keywords}{\endkeywords}

\title{\LARGE \bf Efficient   mmWave Perception for Through-Occlusion Robotic Retrieval}

\begin{document}
\bstctlcite{IEEEtran:BSTcontrol}

\newsavebox{\teaserbox}
\sbox{\teaserbox}{\includegraphics[width=0.95\textwidth]{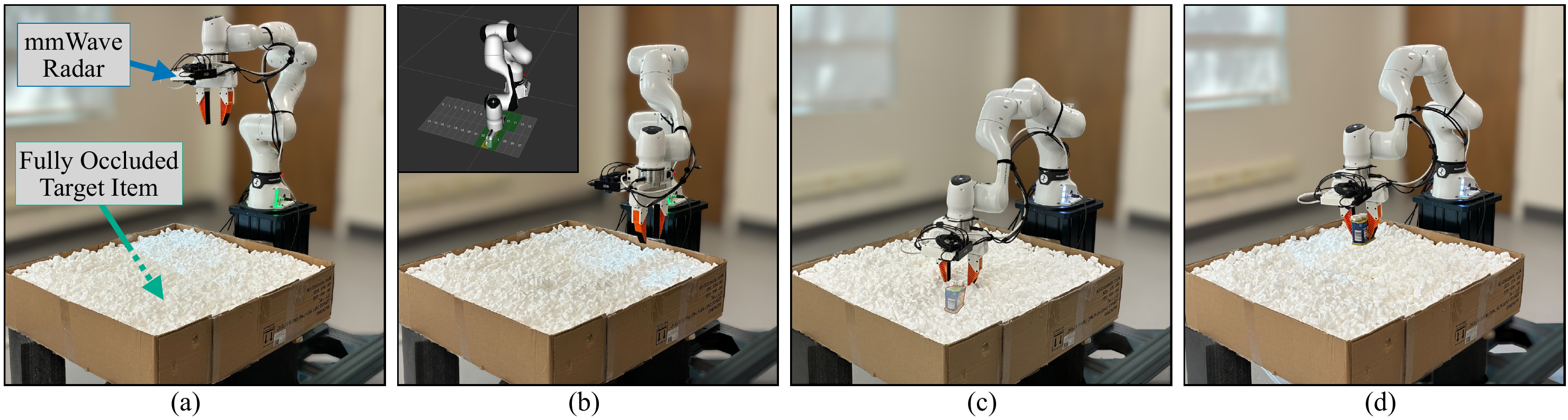}}
\IEEEaftertitletext{\begin{center}
\usebox{\teaserbox}
\captionof{figure}{\textbf{Robotic retrieval of a fully occluded object with efficient mmWave perception.} (a) A robotic arm with a mmWave radar mounted on its wrist, and a target item buried in a box of packing peanuts, invisible to any camera. (b) The robot scans the workspace with the radar, where an RL agent actively selects which patch to scan next. The inset is a schematic. (c) After scanning, the robot locates the object through the occlusion, plans a grasp, and reaches for it; the hidden object (semi-transparent) is for illustration only. (d) The robot extracts the target from the box. All photo backgrounds are blurred.}
\label{fig:teaser}
\end{center}
}

\author{Jiacheng Cheng, Aliaa Mahgoub, and Tara Boroushaki%
\thanks{The authors are with the Department of Electrical and Computer Engineering,
        Yale University, New Haven, CT 06511 USA}%
\thanks{This work has been submitted to the IEEE for possible publication. Copyright may be transferred without notice, after which this version may no longer be accessible.}%
}

\maketitle

\begin{abstract}
Robots are expected to retrieve and manipulate items in fully occluded or cluttered settings, e.g., in warehouses, manufacturing plants, and homes. However, today's robots perceive their surroundings mainly with cameras, which are inherently limited to the line of sight.
This paper introduces \name, a robotic system that can see through occlusions and retrieve fully occluded objects using a commercial off-the-shelf millimeter-wave (mmWave) radar. \name\ introduces two key robotic primitives: 1) RL-Scan learns where to acquire mmWave measurements of a target whose location and appearance are unknown, in order to perceive it at high resolution through occlusions without a time-consuming full scan. 2) OccGrasp converts the through-occlusion mmWave image into grasp candidates and validates them in a physics simulator before execution.
Our prototype, built on a Franka arm with a wrist-mounted radar, retrieves fully occluded objects in 98 of 110 real-world trials, matching a full scan while halving the scanning time. \name\ shows that mmWave radar can guide not only perception but also manipulation, enabling robots to operate in occluded environments where cameras fall short.

\end{abstract}


\section{Introduction}

There has been increasing interest in robots that can find and retrieve
items in unstructured environments such as manufacturing plants,
warehouses, and homes~\cite{danielczuk2019mechanical,huang2022mechanical,
xu2025tactile}.
Consider a manufacturing plant where a new tool arrives in a box
filled with packing peanuts.
A robot that needs the tool for an assembly task cannot see it:
its camera sees only the surface of the peanuts,
so it does not know whether the tool is in the box,
where it is, or how to grasp it.
With a camera alone, the robot's only option is to remove the peanuts
one grasp at a time until the tool becomes visible.
Warehouses face the same problem at a much larger scale.
U.S. retailers projected \$849.9 billion in returned merchandise
in 2025~\cite{nrf2025returns},
and an estimated 9.5 billion pounds of returned goods end up
in U.S. landfills every year~\cite{optoro2022impact}.
Before a returned item can be restocked rather than discarded,
it must be located and identified,
often inside its packaging or mixed with other items. Additionally,
at home, an assistive robot may need to find a pill bottle
at the bottom of a cluttered drawer or under a blanket.
In all of these cases the target is fully occluded,
and a robot that relies on vision must declutter until the target appears~\cite{danielczuk2019mechanical},
which takes longer as the pile grows.

In contrast to cameras, which need a clear line of sight to the target, radio frequency (RF) signals can traverse everyday occlusions such as cardboard, plastic, drywall, plywood, etc. This is the same property that lets a laptop connect to a WiFi router in another room, or a Bluetooth headset stay paired with  a cellphone in a pocket. Millimeter-wave (mmWave) radars use the RF signal at a higher frequency than WiFi (30-300GHz), and are widely deployed in real-world applications, such as in airport body scanners which image to look for weapons hidden under clothing. However, these scanners operate in spectrum reserved for government security applications, and radars available for industrial and commercial use have around $10\times$ less bandwidth, which limits the resolution they can achieve.

Prior work on through-occlusion RF perception falls into three categories. The first is mmWave perception for autonomous cars~\cite{paek2022kradar,palffy2022vod,yao2023radar}. These systems work through fog, rain, and snow, but they are designed to detect and classify large objects such as a car, a pedestrian, or a cyclist, and cannot recover the centimeter-scale geometry of everyday objects that a robot needs in order to grasp them. The second category is mmWave imaging of small objects. MITO \cite{dodds2025mito} images everyday objects inside sealed boxes, but scans the entire region, which takes a long time (around 15-20 minutes per object). GeRaF~\cite{lu2025geraf,lu2026seeing} reconstructs 3D geometry with neural fields, but their reconstruction requires hours of per-object optimization. Neither can use its mmWave perception for any robotic action. The third category is RFID-based robotic retrieval. RFusion \cite{boroushaki2021rfusion} and FuseBot \cite{boroushaki2022fusebot} retrieve items from under piles, but their perception relies on RFID tags attached to the items, which requires instrumenting the environment beforehand.

The first challenge is that high resolution and efficiency are at odds in mmWave imaging. To image an object at sub-centimeter scale, the radar needs to collect measurements over a large aperture. Airport body scanners achieve this with large antenna arrays that span the full height of a person, combined with wide bandwidth for depth resolution. A robot, in contrast, has to synthesize a comparable aperture with a small radar on its wrist by physically moving it and measuring at many positions, which is not efficient for a typical workspace or for time-sensitive logistical environments such as warehouses and manufacturing plants. The second challenge is that a mmWave image has different characteristics from an RGB-D image: no color, and noisier 3D reconstruction. Existing grasping algorithms~\cite{newbury2023deep,fang2023anygrasp} are typically designed for high-fidelity point clouds generated by RGB-D cameras. We need high-resolution \textit{see-through} perception with as few measurements as possible, along with grasping algorithms specialized for this modality.

Finally, we present \name\ (illustrated in Fig.~\ref{fig:teaser}), a robotic system that uses a wrist-mounted mmWave radar to efficiently find and retrieve fully occluded objects. In Fig.~\ref{fig:teaser}a, the target, a metal can, is buried in a box of packing peanuts and is invisible to a camera. Instead of scanning the full aperture covering the entire box, \name\ divides the workspace into patches and uses a learned policy to choose which patch to scan next and to decide when the target has been imaged well enough to stop (Fig.~\ref{fig:teaser}b). It then plans a grasp from the resulting mmWave image, reaches through the peanuts (Fig.~\ref{fig:teaser}c), and lifts the can out of the box (Fig.~\ref{fig:teaser}d).

\noindent
This paper makes three main contributions:

\begin{itemize}
    \item \textbf{RL-Scan.} A new reinforcement learning (RL) framework for efficient mmWave perception through occlusions. We formulate the scanning process as a partially observable Markov decision process, and learn a policy that plan a selective scanning strategy.
    \item \textbf{OccGrasp.} A new primitive for mmWave-based robotic retrieval through occlusions. We generate 6-DoF grasp candidates from the mmWave-based geometry, validate them in a physics simulator, and execute a validated grasp with the robot in the real world.
    \item \textbf{\name.} An end-to-end prototype and evaluation. We built \name\ using a Franka Research 3 robot arm with a UMI gripper~\cite{chi2024universal} and a wrist-mounted TI AWR1843BOOST radar with a DCA1000EVM evaluation board, operating within the FCC band allocated for industrial use. Across 110 trials, \name\ retrieves fully occluded objects with an 89.1\% success rate, matching the full-aperture baseline while scanning $2\times$ faster. To the best of our knowledge, \name\ is the first system to perform end-to-end mechanical search in fully occluded settings using mmWave for both perception and manipulation, with no RF infrastructure and no camera.
\end{itemize}

\section{Related Works}

\subsection{Vision- and Contact-Based Perception for Robotics}
Robotic perception for manipulation is predominantly vision-based:
grasp synthesis, object pose estimation, and the visuomotor policies
that dominate recent manipulation research all rely on
cameras~\cite{fang2023anygrasp,chi2025diffusion}.
Cameras, however, require a clear line of sight to the target.
When the object is enclosed in a box or buried under a pile,
a vision-based system must physically remove occluding objects
until the target becomes visible,
a process known as mechanical
search~\cite{danielczuk2019mechanical,huang2022mechanical}.
This process is slow,
and its cost grows with the amount of clutter covering the target.

Tactile sensing is a complementary modality,
used mainly to improve grasp stability and in-hand
manipulation~\cite{calandra2018more,touch-dexterity}.
However a tactile sensor only senses
the surface it is pressing against,
so finding an occluded object by touch means probing the scene
one contact at a time.
Prior systems search by touch for objects buried in granular
media~\cite{jia2022autonomous,xu2025tactile}
or hidden in clutter~\cite{zhong2022soft,pai2023tactofind},
but they need many probing contacts to localize the target,
and each contact can disturb the scene.
They also rely on specialized tactile fingertips,
which are costly and wear under repeated
contact~\cite{lambeta2020digit}.

\subsection{Through-Occlusion RF Perception and Manipulation}
To sense objects that are occluded from view, researchers have investigated RF signals since RF can pass through many common occluders.

\subsubsection{High Resolution mmWave Imaging of Everyday Objects} In prior work, MITO~\cite{dodds2025mito} images occluded everyday objects, but it has to scan the entire workspace region fully, which takes a long time. mmNorm~\cite{mmnorm} improved reconstruction quality compared to MITO by estimating surface normals, at a similar acquisition cost and higher computation cost. Other works, such as Wave-Former~\cite{dodds2026wave}, build on mmNorm and infer the 3D geometry of objects using a shape completion model, but it also requires dense data collection and heavy computation. Additionally, GeRaF~\cite{lu2025geraf,lu2026seeing} reconstructs 3D geometry from fewer mmWave measurements, but requires hours of per-object optimization. These systems are not only slow; they also do not act on what they perceive. They only produce images, not manipulation strategies, and their acquisition and processing times are orders of magnitude longer than a manipulation task in a logistics setting allows.

\subsubsection{RFID-Based Robotic Retrieval} RF-Grasp~\cite{rfgrasp} locates, identifies, and grasps fully occluded objects, and RFusion~\cite{boroushaki2021rfusion} and FuseBot~\cite{boroushaki2022fusebot} declutter and retrieve items from under piles. All three perceive through RFID tags attached to the items in the pile, so the environment must be partially instrumented in advance. This restricts them to settings prepared for them beforehand, and rules out the unseen general environments.
\section{mmWave Synthetic Aperture Radar Preliminaries}\label{sec:prelim}
\begin{figure}[t]
  \centering
  \setlength{\tabcolsep}{2.5pt}
  \begin{tabular}{@{}cc@{}}
    \includegraphics[height=1.6in]{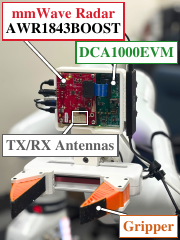} &
    \includegraphics[height=1.6in]{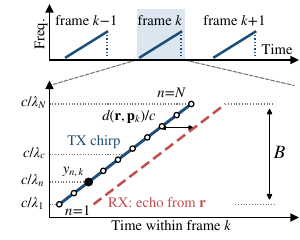} \\
    \footnotesize (a) Wrist-mounted radar &
    \footnotesize (b) FMCW chirps \\
  \end{tabular}
  \caption{(a) A TI AWR1843BOOST mmWave radar and a DCA1000EVM capture board are mounted on the robot wrist above the gripper; the radar has transmitter (TX) and receiver (RX) antennas. (b) The radar transmits one chirp per frame $k$ (top). Within frame $k$ (bottom), the chirp sweeps the bandwidth $B$. Its $N$ complex samples $y_{n,k}$ correspond to wavelengths $\lambda_n$ around the center wavelength $\lambda_c$, and the echo from a point scatterer at $\mathbf{r}$ arrives after the round-trip delay $d(\mathbf{r},\mathbf{p}_k)/c$.}
  \label{fig:hardware}
\end{figure}

\noindent\textbf{mmWave SAR Imaging.} A mmWave radar transmits frequency-modulated chirps and records their reflections (Fig.~\ref{fig:hardware}(b)). Its range resolution $\delta_z = c/2B$ is set by the bandwidth $B$, whereas its cross-range resolution is limited by the physical size of its antenna array. For example, as illustrated in Fig.~\ref{fig:hardware}(a), the TI AWR1843BOOST radar used in this work has a limited antennas array that spans only a few wavelengths, so its native cross-range resolution is far too coarse for grasping. Synthetic Aperture Radar (SAR) removes this limit: as a robot arm moves the radar, the radar measures the scene from many positions, and these measurements are combined coherently to form a synthetic aperture far larger than the device itself. This principle has been used in prior mmWave and RF imaging systems for decades~\cite{Pr2,portableKband,yanik2020testbed,dodds2025mito}. In our setup, the robot moves a wrist-mounted radar over a planar aperture of size $D_x\times D_y$ parallel to the top of the bin. Each frame $k$ is captured at radar position $\mathbf{p}_k\in\mathbb{R}^3$, obtained by interpolating the time-stamped robot trajectory, and consists of $N$ complex samples $\mathbf{y}_k=[y_{1,k},\dots,y_{N,k}]^\top\in\mathbb{C}^N$, where sample $y_{n,k}$ corresponds to wavelength $\lambda_n$ (Fig.~\ref{fig:hardware}(b)). Let $\mathcal{X}=\{(\mathbf{y}_k,\mathbf{p}_k)\}_k$ denote the frames collected by a full scan of the aperture. SAR image~\cite{yanik2020testbed} forms a complex-valued 3D image whose value at voxel $\mathbf{r}$ by
\begin{equation}
  \textstyle g(\mathbf{r};\mathcal{X}) =\sum_{(\mathbf{y}_k,\mathbf{p}_k)\in\mathcal{X}}\sum_{n=1}^{N} y_{n,k}\, e^{\,j 2\pi d(\mathbf{r},\mathbf{p}_k)/\lambda_n},
  \label{eq:bp}
\end{equation}
where $d(\mathbf{r},\mathbf{p}_k) = 2\lVert \mathbf{r}-\mathbf{p}_k\rVert$ is the round-trip distance from the radar at $\mathbf{p}_k$ to voxel $\mathbf{r}$. Hereafter, we call $g$ the SAR imaging operator and denote by $g(\mathcal{X})\coloneqq g(\cdot\,;\mathcal{X})$ the whole image formed from the frames in $\mathcal{X}$; the same notation applies to any subset of frames. We write $\mathbf{x}\coloneqq g(\mathcal{X})$ for the full-aperture image. The normalized magnitude $|\mathbf{x}|$ gives the reflected power at $\mathbf{r}$ and forms the 3D mmWave heatmap. 

The synthesized aperture yields a cross-range resolution of $\delta_x{=} \lambda_c z_0/2D_x$ (and likewise for $y$), where $\lambda_c$ is the center wavelength and $z_0$ is the target range~\cite{dodds2025mito}. Hence, a higher-resolution image  requires a larger aperture and a longer scan.

\noindent{\textbf{Additivity of SAR Imaging.}
Eq.~\eqref{eq:bp} is a sum over frames, so the image formed from two disjoint sets of frames $\mathcal{A},\mathcal{B}\subseteq\mathcal{X}$ is the sum of their images, $g(\mathcal{A}\cup\mathcal{B}) = g(\mathcal{A}) + g(\mathcal{B})$. For a \emph{static} scene, the image thus depends only on \emph{which} frames were captured, not on their order, and a partial scan yields a partial image that later frames refine.}

\noindent{\textbf{Specular Reflections.}
 At mmWave frequencies, reflections off most objects are primarily specular~\cite{mmnorm,dodds2025mito}: the radar receives a reflection from a portion of a surface only at the positions toward which the normal of that portion points~\cite[Sec.~2.1]{mmnorm}. A portion of the target's surface therefore appears in the image only if the frames captured at those positions are included, whereas frames captured elsewhere receive almost no reflection from the target, and adding them leaves its image nearly unchanged. Not all frames are needed to image the target. Moreover, the target usually occupies only a small part of the box, the rest being packing material. Scanning a limited portion of the aperture can thus yield nearly the same information of the target as a full scan, but which portion depends on the target's unknown location and shape.}

\noindent{\textbf{Patch-by-Patch Scanning.}
Using this insight, we therefore formalize scanning as selecting patches. We partition the aperture into an $H{\times}W$ grid of rectangular patches of size $w_x{\times}w_y$, with $w_x{=}D_x/W$ and $w_y{=}D_y/H$. Each patch is scanned in one continuous pass, in which the radar follows a raster (boustrophedon) trajectory and records frames continuously. $\mathcal{X}(i)\subseteq \mathcal{X}$ denotes all frames whose positions $\mathbf{p}_k$ fall inside patch $i$, so that $\mathcal{X}(1),\dots,\mathcal{X}(HW)$ form a partition of $\mathcal{X}$. A conventional full SAR scan corresponds to the degenerate case $H{=}W{=}1$. By additivity, the complex-valued image formed from any set of scanned patches, indexed by $\mathcal{I}{\subseteq}\{1,\dots,HW\}$, is the sum of the per-patch sub-images,
\begin{equation}
  \textstyle g\big(\bigcup_{i\in\mathcal{I}} \mathcal{X}(i)\big) = \sum_{i\in\mathcal{I}} g\big(\mathcal{X}(i)\big),
  \label{eq:additive}
\end{equation}
and in particular $g(\mathcal{X})=\sum_{i=1}^{HW} g(\mathcal{X}(i))$ for the full aperture. The image can thus be updated incrementally: scanning one more patch $i$ simply adds $g(\mathcal{X}(i))$ to the current image.}

\section{Method}

\subsection{Efficient mmWave Perception by Reinforcement Learning}\label{sec:active}
So far, we introduced how the mmWave SAR imaging can be utilized for through-occlusion perception and formulated by a patch-by-patch sequential process. We next aim to learn a policy that adaptively determines which patch to scan next based on the measurements acquired so far. At each step $t$, the agent selects an action $a_t\in\mathcal{A}=\{1,\dots,HW\}$, i.e.\ the index of the next patch to scan. A binary mask $\mathbf{M}_t\in\{0,1\}^{H\times W}$, whose entry $\mathbf{M}_t(i)$ corresponds to patch $i$, records which patches have been scanned before step $t$, so that the frames collected so far and the corresponding reconstruction are
\begin{equation}
  \mathcal{X}_t=\bigcup_{i:\,\mathbf{M}_t(i)=1} \mathcal{X}(i), \qquad \hat{\mathbf{x}}_t=g(\mathcal{X}_t).
  \label{eq:partial}
\end{equation}
After patch $a_t$ is scanned, they are updated as
\begin{equation}
  \mathcal{X}_{t+1} = \mathcal{X}_t \cup \mathcal{X}(a_t), \qquad \mathbf{M}_{t+1} = \mathbf{M}_t + \mathbf{E}^{a_t},
  \label{eq:transition}
\end{equation}
where $\mathbf{E}^{a_t}\in\{0,1\}^{H\times W}$ is the one-hot encoding of $a_t$, i.e.\ $\mathbf{E}^{a_t}(i)=1$ if $i=a_t$ and $0$ otherwise. The full-aperture reconstruction $\mathbf{x}$ serves as the ground truth, but it is unobservable until all patches have been scanned. Since the information relevant to future scanning decisions is only partially revealed by the measurements acquired so far, we formulate selective mmWave SAR imaging as a partially observable Markov decision process (POMDP):
\begin{itemize}
    \item Observation: The measurements available to the agent at step $t$, $o_t\coloneqq\{\mathcal{X}_{t-1},\mathbf{M}_{1:t},\hat{\mathbf{x}}_{1:t-1}\}$. \footnote{In practice, the frames and reconstructions lag one step behind the mask because of the observation delay.
    This delay is because saving the raw radar data to disk and running SAR imaging take a non-negligible amount of time. Instead of keeping the robot idle until the image of the latest patch is calculated, the agent selects $a_t$ while the frames $\mathcal{X}(a_{t-1})$ are still being processed. The most recent reconstruction available at step $t$ is therefore $\hat{\mathbf{x}}_{t-1}=g(\mathcal{X}_{t-1})$, which does not yet include patch $a_{t-1}$.
    }
    \item State: The union of observation set and the ground-truth image $s_t\coloneqq o_t\cup\{\mathbf{x}\}$.
    \item Action set: The set of remaining valid actions, i.e.\ the patches not yet scanned, $\mathcal{A}_t\coloneqq\{i\in\mathcal{A} \mid \mathbf{M}_t(i)=0\}$.
    \item Transition model: Eq.~\eqref{eq:transition}.
    \item Observation model: After taking action $a_t$, the agent receives $\hat{\mathbf{x}}_{t}=g(\mathcal{X}_{t})=\hat{\mathbf{x}}_{t-1}+g(\mathcal{X}(a_{t-1}))$, computed incrementally by Eq.~\eqref{eq:additive}.
    \item Reward: $R(s_t,a_t)\coloneqq\alpha R^{\mathrm{recon}} - \beta C^{\mathrm{time}}$, where $R^{\mathrm{recon}}$ denotes the improvement in reconstruction quality, $C^{\mathrm{time}}$ denotes the time cost incurred by taking action $a_t$, and $\alpha,\beta>0$ are positive multipliers balancing two terms.
    \item Termination: The episode terminates when either the reconstruction reaches the target quality defined below or all actions have been taken.
\end{itemize}

To solve the resulting POMDP, we employ Proximal Policy Optimization (PPO)~\cite{schulman2017proximal}, a state-of-the-art deep reinforcement learning algorithm that has been widely adopted across different communities. The PPO agent is an actor-critic network with two output heads. Specifically, the actor head defines a categorical distribution $\pi(a \mid o_t)$ over the $HW$ candidate patches, from which the next patch to scan is sampled, while the critic head outputs a scalar estimate $V(o_t)$ of the expected discounted return under the current observation.  More implementation details are as follows.

\begin{figure}[t]
    \centering
    \includegraphics[width=\linewidth]{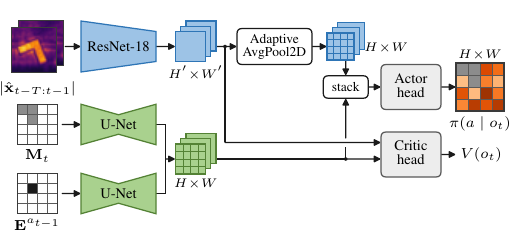}
    \caption{\textbf{Architecture of the PPO agent.} The $T$ most recent heatmaps $|\hat{\mathbf{x}}_{t-T:t-1}|$ are first averaged along the $z$-axis and then fed to a ResNet-18 as a $T$-channel input. The scan mask $\mathbf{M}_t$ and previous action $\mathbf{E}^{a_{t-1}}$ are encoded by shallow U-Nets on the $H\times W$ patch grid. The actor pools the image features onto the same grid, stacks them channel-wise with the grid features, and outputs one logit per patch; scanned patches (gray) are masked out. The critic globally pools the image and grid features and regresses $V(o_t)$.}
    \label{fig:network}
\end{figure}

\noindent\textbf{Network Architecture.} As illustrated in Fig.~\ref{fig:network}, the actor-critic network takes three inputs: the $T$ most recent mmWave images available to the agent, $\hat{\mathbf{x}}_{t-T:t-1}$, the cumulative scan mask $\mathbf{M}_t$, and the one-hot encoding $\mathbf{E}^{a_{t-1}}$ of the previous action. Each image is cumulative, i.e., formed from all patches scanned up to that step (Eq.~\eqref{eq:partial}), and is fed to the network as a 2D heatmap obtained by averaging its magnitude along the $z$-axis. These inputs play complementary roles. The $T$ images, stacked across time as $T$ channels, reveal how the image is evolving and hence where information has yet to saturate. The mask $\mathbf{M}_t$ lets the agent distinguish patches that are genuinely empty from those that have not been scanned yet; it also shows how much of the aperture remains uncovered, which the critic needs to estimate the return still attainable before termination. The previous action $\mathbf{E}^{a_{t-1}}$ indicates the current radar position, which determines the inter-patch travel cost and thus lets the agent trade off informative but distant patches against nearby ones. The images are encoded by a ResNet-18~\cite{he2016deep} into a spatial feature map, while $\mathbf{M}_t, \mathbf{E}^{a_{t-1}} \in \{0,1\}^{H\times W}$ are each encoded by a shallow U-Net~\cite{ronneberger2015u} that preserves the grid size, and the two outputs are concatenated into an $H\times W$ grid feature. The actor adaptively average-pools the image feature map onto the same $H\times W$ grid, stacks it channel-wise with the grid feature, and outputs an $H\times W$ map of logits, one per patch; the logits of scanned patches are masked out, so that $\pi(\cdot\mid o_t)$ is supported only on $\mathcal{A}_t$. The critic globally pools the image feature map and the grid feature, concatenates them, and regresses $V(o_t)$ with an MLP.

\begin{figure*}[t]
  \centering
  \setlength{\tabcolsep}{2pt}
  \begin{tabular}{@{}cccccc@{}}
    \includegraphics[width=0.13\linewidth]{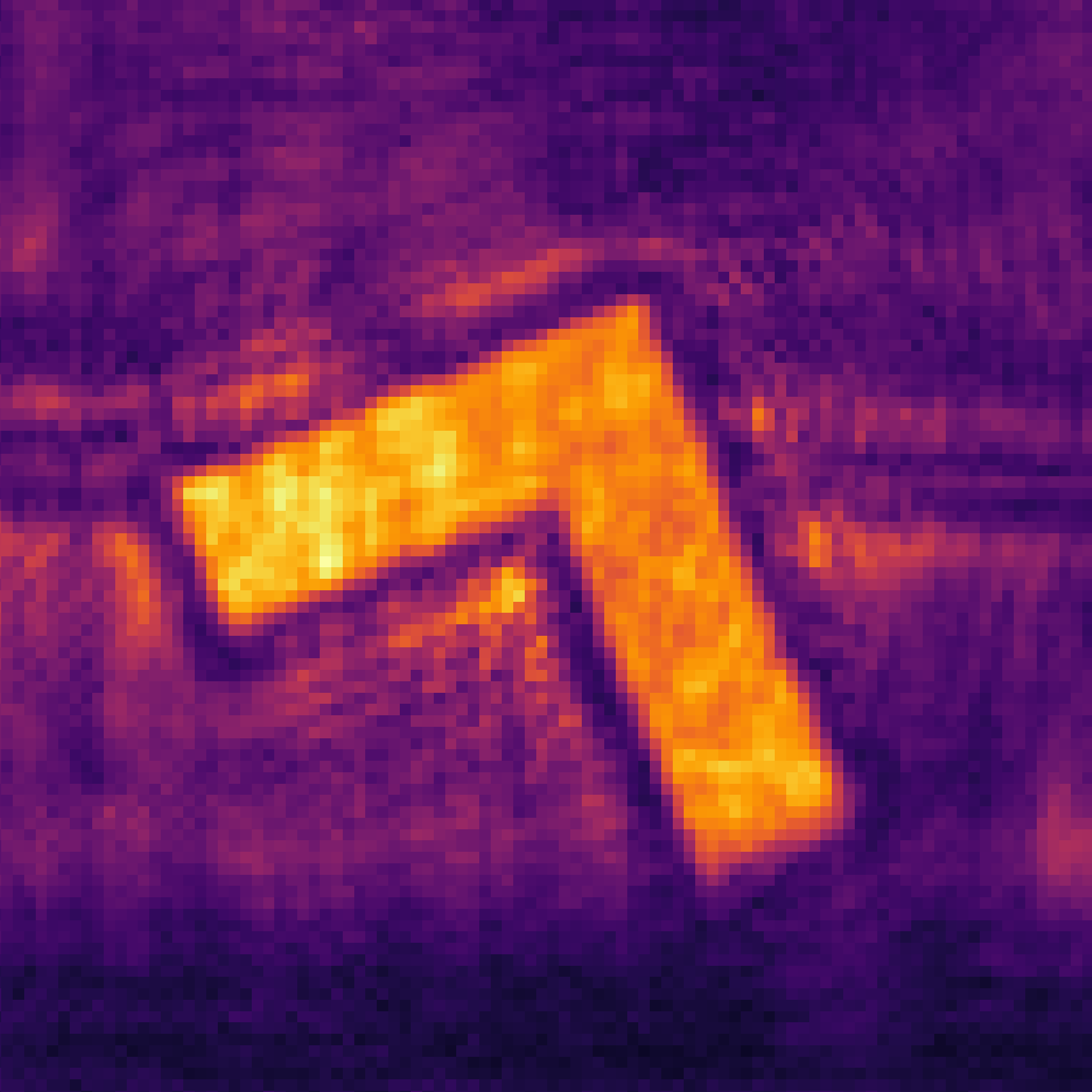} &
    \includegraphics[width=0.13\linewidth]{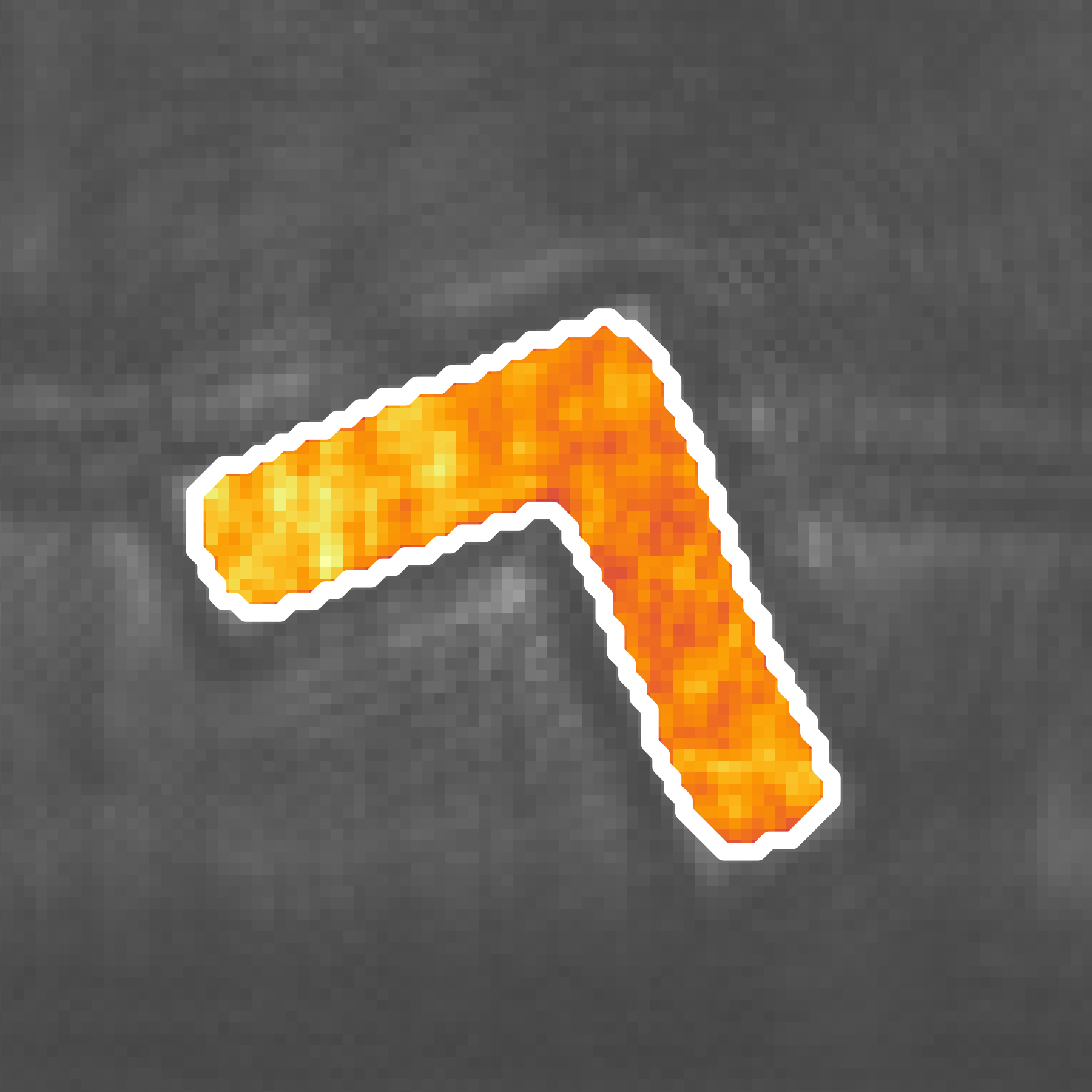} &
    \includegraphics[width=0.13\linewidth]{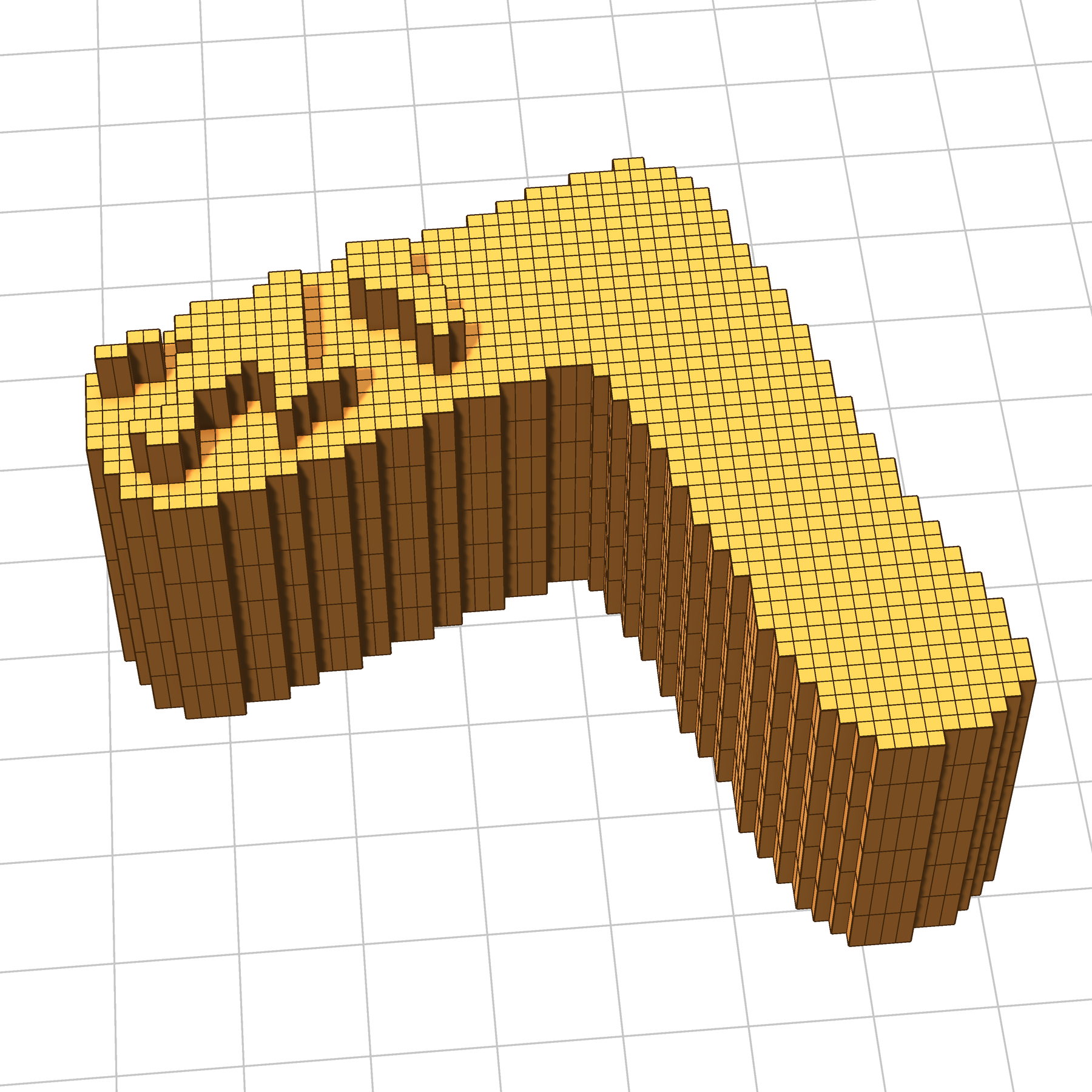} &
    \includegraphics[width=0.13\linewidth]{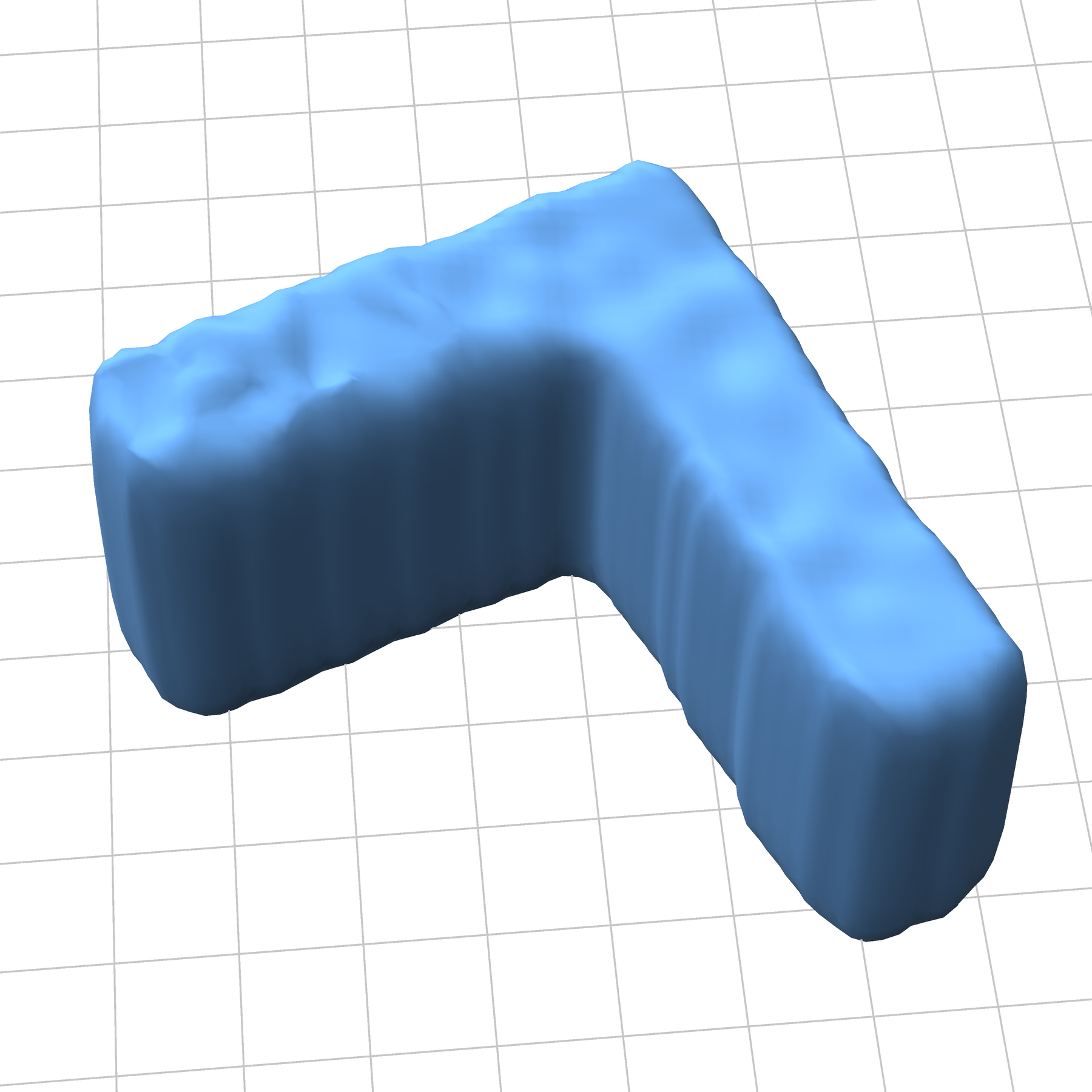} &
    \includegraphics[width=0.13\linewidth]{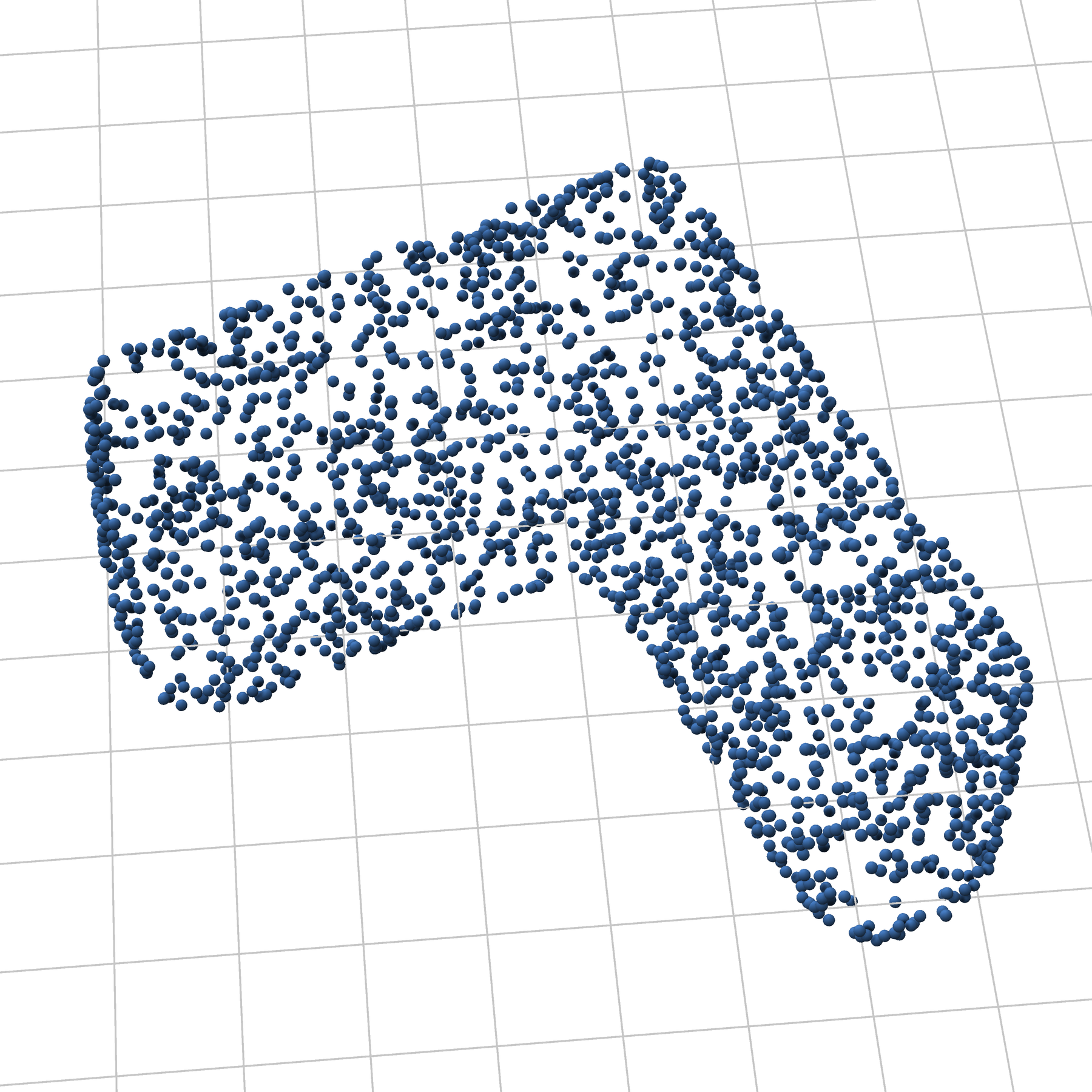} &
    \includegraphics[width=0.13\linewidth]{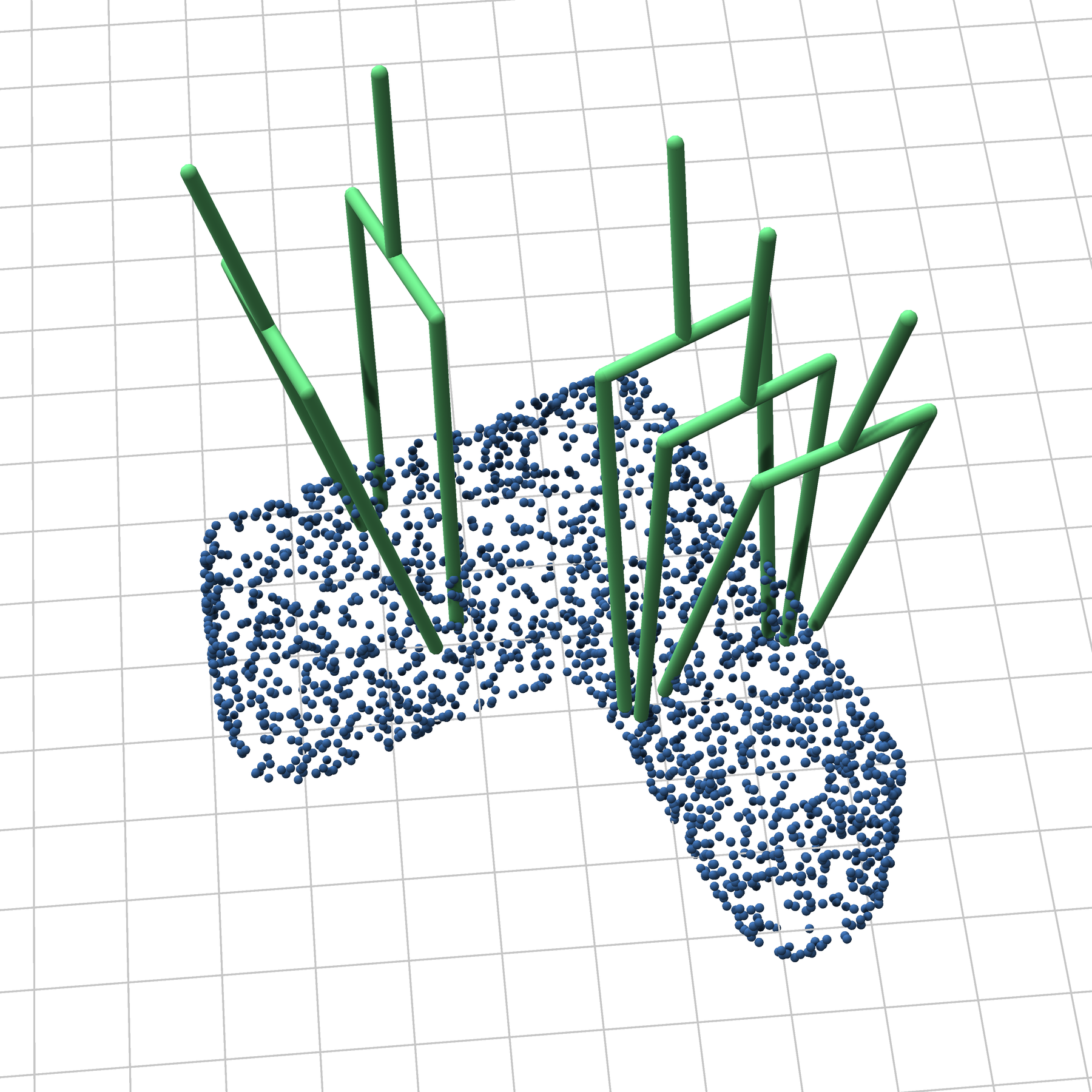} \\
    \footnotesize (a) mmWave image &
    \footnotesize (b) segmentation mask &
    \footnotesize (c) object voxel &
    \footnotesize (d) object mesh &
    \footnotesize (e) object point cloud &
    \footnotesize (f) grasp candidates \\
  \end{tabular}
  \caption{From mmWave perception to grasp planning: The object is first segmented in the projected image (a, b), reconstructed as voxels (c) and a surface mesh (d), and sampled into a point cloud (e) on which grasp candidates are generated and validated in simulation (f).}
  \label{fig:six}
\end{figure*}

\noindent\textbf{Reward Function.} We design the reward function $R(s_t,a_t)$ as follows. The reconstruction reward is the improvement in reconstruction quality brought about by the current action,
\begin{equation}
R^{\mathrm{recon}}=\mathrm{SSIM}(|\hat{\mathbf{x}}_{t+1}|; |\mathbf{x}|)-\mathrm{SSIM}(|\hat{\mathbf{x}}_{t}|; |\mathbf{x}|),
\end{equation}
where $\mathrm{SSIM}(\hat{\mathbf{x}}_t; \mathbf{x})$ is the structural similarity index measure (SSIM) of the reconstructed mmWave heatmap $|\hat{\mathbf{x}}_t|$ with respect to the ground truth $|\mathbf{x}|$. For the time cost, we model the radar motion as uniform linear motion, neglecting acceleration and deceleration. The radar first travels in a straight line of length $s^{\mathrm{inter}}$ from the previously scanned patch $a_{t-1}$ to patch $a_t$ at a constant speed $v^{\mathrm{inter}}$, and then follows the raster trajectory of patch $a_t$, of length $s^{\mathrm{intra}}$, at a constant speed $v^{\mathrm{intra}}$ while recording frames. Since no frames are recorded in transit, $v^{\mathrm{inter}}$ can be set much higher than $v^{\mathrm{intra}}$. The time cost of scanning patch $a_t$ is therefore $C^{\mathrm{time}} = \frac{s^{\mathrm{intra}}}{v^{\mathrm{intra}}} + \frac{s^{\mathrm{inter}}}{v^{\mathrm{inter}}}$.
Since the agent receives the negative reward $-\beta C^{\mathrm{time}}$ at every step, the agent is incentivized to obtain a high-quality image as early as possible.

\noindent\textbf{Termination Condition.} During training, an episode terminates once the reconstruction reaches a \emph{target quality}, i.e., once it is close enough to the full-aperture reconstruction that scanning further patches is unnecessary, or once all patches have been scanned. We measure this closeness with two metrics computed between the current heatmap $|\hat{\mathbf{x}}_t|$ and the ground truth $|\mathbf{x}|$: the SSIM used in the reward, which measures local structural agreement within sliding windows, and the weighted Jaccard similarity~\cite{ioffe2010improved}, which measures how similarly the two heatmaps distribute their energy. The reconstruction is said to reach the target quality once it attains both an SSIM of $0.96$ and a weighted Jaccard similarity of $0.85$. These thresholds follow an empirical rule from practice: above them, the reconstruction shows no perceptible difference from the full-aperture reconstruction.

\noindent\textbf{Stopping Criterion.} At deployment, the full-aperture image is unavailable, so the termination condition used during training cannot be evaluated. We instead use a reference-free rule based on the convergence of the foreground mask segmented from the mmWave image. Whenever a new image becomes available, we extract the foreground mask using a rule-based segmentation procedure (see Sec.~\ref{sec:pc}) and compute its intersection-over-union (IoU) with the mask from the previous step, which measures how much the segmented foreground changed with the last patch. The scan stops once this IoU has stayed above a preset threshold $\tau\in(0,1)$ for $N_{\mathrm{step}}$ consecutive steps,  or when all patches have been scanned.

\subsection{Through-Occlusion Grasping with mmWave Perception}\label{sec:pc}
We consider through-occlusion robotic grasping as an important downstream application of mmWave perception. Specifically, our goal is to grasp objects buried in a box filled with packing peanuts most of which are made of polystyrene, a packaging material widely used in logistics and manufacturing. This is application with potential and practical value in real-world warehouse and manufacturing scenarios, where robots are often required to retrieve items from boxes or containers filled with packing materials.

Because polystyrene peanuts are highly transparent to mmWave signals, the mmWave-based 3D point cloud of the target object can be recovered from the mmWave perception, even when the object is fully occluded by the packing material. The reconstructed point cloud is then used for grasp planning. However, classical grasping algorithms designed for RGB-D point clouds cannot be directly applied to mmWave point clouds due to the substantial gap between the two sensing modalities. In particular, mmWave point clouds can be noisier and less complete~\cite{mmnorm,dodds2026wave}. We therefore develop a two-stage grasping pipeline tailored to mmWave perception, illustrated in Fig.~\ref{fig:six}:

\noindent\textit{1) Point cloud generation:} We first average the 3D mmWave heatmap along the $z$-axis to obtain a 2D heatmap (Fig.~\ref{fig:six}(a)) and extract the foreground region from it (Fig.~\ref{fig:six}(b)). Within this region, we then apply per-voxel thresholding to the 3D heatmap to construct a 3D occupancy grid (Fig.~\ref{fig:six}(c)). In both steps, the threshold is determined automatically using Otsu's method~\cite{otsu1979threshold}. Finally, we reconstruct the object surface mesh from the occupancy grid using the marching cubes algorithm~\cite{lorensen1987marching} (Fig.~\ref{fig:six}(d)) and sample the object point cloud on it (Fig.~\ref{fig:six}(e)).

\noindent\textit{2) Grasp planning:} To generate grasp proposals, we use a heuristic, geometry-based sampler~\cite{murali2026graspgen} to sample 6-DoF grasp candidates (Fig.~\ref{fig:six}(f)) that approach the object from above, i.e., whose approach direction deviates from the downward vertical direction ($-z$) by less than $15^\circ$, since the object can only be reached through the open top of the box. These candidates are checked for collision against the reconstructed object mesh , and those in collision are discarded. The remaining collision-free candidates are validated by grasping tests in simulation~\cite{mittal2025isaaclab}, and one of the candidates that succeed in simulation is selected for execution.

\section{Evaluation and Results}
In this section, we aim to answer four questions. (Q1) Does RL-Scan achieve a better trade-off between image quality and scanning cost than non-adaptive and heuristic scanning strategies? (Q2) Does the reference-free stopping criterion end the scan early without degrading the image quality? (Q3) Is OccGrasp effective in the real world, i.e., does it reliably grasp fully occluded objects from their mmWave images? (Q4) Does \name, which combines RL-Scan with OccGrasp, scan efficiently in the real world without harming the retrieval success rate? We first answer Q1 and Q2 offline on a real-world mmWave dataset (Sec.~\ref{sec:offline}), and then Q3 and Q4 through 220  real-world  retrieval trials (Sec.~\ref{sec:exp-robot}).

\begin{figure*}[t]
    \centering
    \begin{minipage}[t]{0.72\textwidth}
    \centering
    \includegraphics[width=\linewidth]{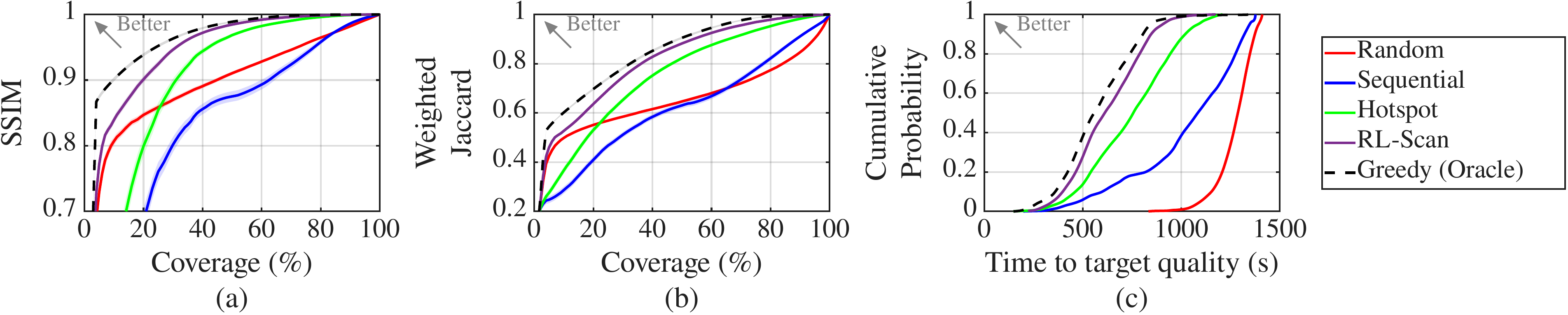}
    \caption{Scanning efficiency on the full MITO test set (All). (a) SSIM and (b) weighted Jaccard similarity versus coverage; lines show the mean over episodes and shaded bands its 95\% confidence interval. (c) Cumulative distribution of the time to target quality. In all panels, curves toward the upper left are better. \texttt{Greedy (Oracle)} is shown dashed because it is not realizable in practice.}
    \label{fig:combined-curves}
    \end{minipage}\hfill
    \begin{minipage}[t]{0.26\textwidth}
    \centering
    \includegraphics[width=\linewidth]{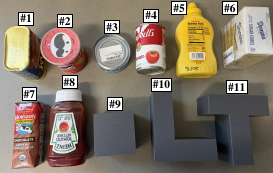}
    \caption{Test objects for real-world through-occlusion robotic retrieval, numbered as in Table~\ref{tab:on-robot-results}.}
    \label{fig:objects}
    \end{minipage}
\end{figure*}

\subsection{Offline Evaluation on the MITO Dataset}\label{sec:offline}

\noindent\textbf{Dataset.} We  compare scanning strategies and stopping criteria on MITO~\cite{dodds2025mito}, a real-world mmWave SAR imaging dataset collected with a commercial off-the-shelf radar. Specifically, we take its 77\,GHz scans, which match the operating band of the radar in our real-world prototype. Of the 76 YCB objects in MITO, we exclude those that are very small or poorly imaged by the radar, such as the foam brick and the plastic bolt, leaving 48 objects. We train on the line-of-sight scans of these objects and test on their occluded scans. Each test object thus also appears during training, but only in line-of-sight captures, so this evaluation measures generalization from line-of-sight to occluded scenes rather than to unseen objects. To study the effect of object size, we further group the test objects into Large (19 objects), Medium (8), and Small (21) subsets, following MITO's size annotations.

\noindent\textbf{Replay Environment.} We use an aperture of $D_x\times D_y = 64\,\mathrm{cm}\times 64\,\mathrm{cm}$ and partition it into an $H\times W = 2\times 28$ grid, i.e., $HW=56$ patches of size $w_x\times w_y \approx 2.3\,\mathrm{cm}\times 32\,\mathrm{cm}$.\footnote{We choose elongated patches so that the raster trajectory within each patch consists of long straight sweeps; on a real robot, this reduces the number of turns and hence the time spent accelerating and decelerating.}  Since SAR imaging is additive over patches (Eq.~\eqref{eq:additive}), any scanning sequence can be replayed exactly from a single full-aperture MITO recording. Image quality is therefore computed from real radar measurements; only the scanning time is simulated, using the time cost $C^{\mathrm{time}}$ of Sec.~\ref{sec:active} with $v^{\mathrm{intra}}=0.08$\,m/s and $v^{\mathrm{inter}}=0.5$\,m/s. Both speeds are averages estimated from the MITO recordings.

\noindent\textbf{RL-Scan Training Details.} The RL-Scan agent takes the $T=2$ most recent images as input, and the reward uses $\alpha=5$ and $\beta=0.2$. Each training episode starts from two patches selected from the central region of the aperture. In every episode, we apply a random translation and rotation to the recorded scan as data augmentation. We train for 168k environment steps with 256-step rollouts and a discount factor of $0.99$. Training takes 16 hours on a RTX PRO 6000 GPU.

\noindent\textbf{Scan Strategies.} We compare RL-Scan with three baselines: (i) \texttt{Random}, which selects an unscanned patch uniformly at random at each step; (ii) \texttt{Sequential}, which scans the patches in grid order and, at full coverage, corresponds to the conventional full-aperture scan of prior work~\cite{dodds2025mito}; and (iii) \texttt{Hotspot}, which scans the patch with the strongest reflection in the current image.
In addition, we report a reference for the best image quality achievable at each coverage. The true optimum, i.e., the highest SSIM over all sets with the same number of patches, would require a brute-force search that is computationally intractable. We therefore approximate it with \texttt{Greedy (Oracle)}, which at each step selects the patch that yields the greatest improvement in SSIM. Computing this improvement requires the full-aperture image, so \texttt{Greedy (Oracle)} is not realizable in practice; we include it not as a baseline but as an approximate upper bound on the image quality achievable at each coverage.

\noindent\textbf{Evaluation Protocol.} We evaluate each strategy for 3000 episodes on the full test set and on each size subset. As in training, we apply a random translation and rotation to the recorded scan in each episode, and for all strategies, the first two patches are selected from the central region of the aperture. Unlike a training episode, every evaluation episode continues until all patches are scanned, and we record the image after each patch. The stopping criteria of Q2 are then applied to these recorded sequences, so that they are compared on identical episodes.

\noindent\textbf{Experiment Results.} We now present the results of our offline evaluation, which answer Q1 and Q2.

\begin{table}[t]
    \centering
    \scriptsize
    \caption{Area under the image quality (SSIM / weighted Jaccard similarity) versus coverage curve (AUC $\uparrow$). \texttt{Greedy (Oracle)} is shown as shaded because it is not realizable in practice.}
    \label{tab:auc}
    \setlength{\tabcolsep}{2.5pt}
    \begin{tabular}{lcccc}
        \toprule
        Method & Large & Medium & Small & All \\
        \midrule
        Random     & 0.890\,/\,0.652 & \underline{0.899}\,/\,0.651 & \underline{0.878}\,/\,0.652 & \underline{0.886}\,/\,0.651 \\
        Sequential & 0.837\,/\,0.635 & 0.820\,/\,0.616 & 0.813\,/\,0.612 & 0.815\,/\,0.613 \\
        Hotspot    & \underline{0.897}\,/\,\underline{0.765} & 0.887\,/\,\underline{0.746} & \underline{0.878}\,/\,\underline{0.727} & 0.885\,/\,\underline{0.743} \\
        RL-Scan    & \textbf{0.941}\,/\,\textbf{0.819} & \textbf{0.943}\,/\,\textbf{0.817} & \textbf{0.930}\,/\,\textbf{0.800} & \textbf{0.936}\,/\,\textbf{0.809} \\
        \rowcolor{gray!15}
        Greedy (Oracle) & 0.953\,/\,0.846 & 0.959\,/\,0.846 & 0.947\,/\,0.826 & 0.953\,/\,0.840 \\
        \bottomrule
    \end{tabular}
\end{table}

\noindent\textit{(Q1) Does RL-Scan achieve a better trade-off between image quality and scanning cost than the baselines?}
We first evaluate how quickly each strategy improves image quality as more of the aperture is scanned. Fig.~\ref{fig:combined-curves}(a) and (b) plot the two image-quality metrics of Sec.~\ref{sec:active}, SSIM and weighted Jaccard similarity, against coverage, i.e., the percentage of patches scanned, on All objects; a curve closer to the upper left indicates a better strategy, i.e., one that reaches a higher image quality at a lower coverage. Table~\ref{tab:auc} summarizes each curve by its area under the curve (AUC) on every split; a higher AUC means a higher image quality on average over the whole scan. Here and in Table~\ref{tab:time-to-target}, the best and second-best realizable results are in bold and underlined, respectively. From Fig.~\ref{fig:combined-curves}(a)--(b) and Table~\ref{tab:auc}, we make the following observations:
\begin{itemize}
    \item RL-Scan attains the highest AUC among all realizable strategies on every split and in both metrics, i.e., the best overall trade-off between image quality and coverage. 
    \item In Fig.~\ref{fig:combined-curves}(a) and (b), the RL-Scan curve lies clearly above those of all realizable baselines over almost the entire coverage range; the curves converge only near full coverage, where all strategies have scanned nearly all patches.
    \item The two heuristics (\texttt{Random} and \texttt{Hotspot}) fail in different regimes: in SSIM, \texttt{Random} is better up to about 25\% coverage and \texttt{Hotspot} afterwards, once the object has been found. RL-Scan avoids both failure modes.
\end{itemize}

\begin{table}[t]
    \centering
    \scriptsize
    \caption{P50 / P95 of the time to target quality (s)~$\downarrow$. \texttt{Greedy (Oracle)} (shaded) requires the full-aperture image and is shown for reference only.}
    \label{tab:time-to-target}
    \setlength{\tabcolsep}{2.5pt}
    \begin{tabular}{lcccc}
        \toprule
        Method & Large & Medium & Small & All \\
        \midrule
        Random     & 1305 / 1406 & 1304 / 1405 & 1284 / 1383 & 1282 / 1383 \\
        Sequential & 1033 / 1327 & 1057 / 1352 & 1082 / 1352 & 1082 / 1352 \\
        Hotspot    & \underline{696} / \underline{1017} & \underline{721} / \underline{1036} & \underline{842} / \underline{1116} & \underline{756} / \underline{1089} \\
        RL-Scan    & \textbf{595} / \textbf{899} & \textbf{570} / \textbf{869} & \textbf{645} / \textbf{918} & \textbf{617} / \textbf{900} \\
        \rowcolor{gray!15}
        Greedy (Oracle) & 546 / 848 & 522 / 850 & 596 / 926 & 549 / 847 \\
        \bottomrule
    \end{tabular}
\end{table}

Coverage, however, ignores the transit between patches, which a real robot must pay for. We therefore next evaluate how long each strategy takes to reach the target quality. We define the \emph{time to target quality} as the scanning time at which the image first reaches the target quality of Sec.~\ref{sec:active}; it includes both the raster scan within each patch and the transit between patches. Fig.~\ref{fig:combined-curves}(c) plots its cumulative distribution on All objects, i.e., the fraction of episodes that have reached the target quality as a function of scanning time; a curve closer to the upper left indicates a faster strategy. Table~\ref{tab:time-to-target} reports its median (P50) and 95th percentile (P95) on every split; lower is better. From Fig.~\ref{fig:combined-curves}(c) and Table~\ref{tab:time-to-target}, we make the following observations:
\begin{itemize}
    \item RL-Scan reaches the target quality fastest among all realizable strategies on every split. On All objects, its median time is 617\,s,\footnote{These times are simulated with the scanning speeds of the slower MITO platform. In our real-world prototype \name, the scanning speed is higher, which further reduces the scanning time (Sec.~\ref{sec:exp-robot}).} i.e., $1.8\times$ faster than \texttt{Sequential} (1082\,s) and $1.2\times$ faster than the best baseline, \texttt{Hotspot} (756\,s); the improvement also holds at the 95th percentile (900\,s vs.\ 1089\,s).
    \item RL-Scan performs close to \texttt{Greedy (Oracle)}: its median is within 68\,s of the oracle on All objects (617\,s vs.\ 549\,s). On the Small split, its 95th percentile is even slightly lower (918\,s vs.\ 926\,s). This is possible because \texttt{Greedy (Oracle)} is only locally optimal: it maximizes the per-step SSIM gain, not the time to target quality.
\end{itemize}

\begin{table}[t]
    \centering
    \scriptsize
    \caption{Evaluation of the stopping criteria on the MITO test set. Ours denotes our proposed reference-free stopping criterion. All stopping rules are applied to RL-Scan. Oracle Stop (shaded) is not realizable at deployment and only serves as a reference. Entries are mean$_{\pm\text{std}}$ over the test set.}
    \label{tab:stopping-criterion}
    \setlength{\tabcolsep}{2.5pt}
    \begin{tabular}{lcccc}
        \toprule
        Stopping & Time (s) $\downarrow$ & SSIM $\uparrow$ & W.\ Jaccard $\uparrow$ & Mask IoU $\uparrow$ \\
        \midrule
        Full Scan              & $1394_{\pm 5}$  & 1.000               & 1.000               & 1.000               \\
        Fixed (24/56)          & $595_{\pm 2}$ & $0.977_{\pm 0.024}$ & $0.846_{\pm 0.080}$ & $0.906_{\pm 0.114}$ \\
        Fixed (28/56)          & $695_{\pm 2}$   & $0.985_{\pm 0.017}$ & $0.882_{\pm 0.069}$ & $0.932_{\pm 0.087}$ \\
        Fixed (32/56)          & $795_{\pm 2}$   & $0.990_{\pm 0.012}$ & $0.913_{\pm 0.058}$ & $0.953_{\pm 0.064}$ \\
        Ours                   & $678_{\pm 215}$ & $0.985_{\pm 0.018}$ & $0.886_{\pm 0.015}$ & $0.954_{\pm 0.064}$ \\
        \rowcolor{gray!15}
        Oracle Stop            & $612_{\pm 175}$ & $0.984_{\pm 0.007}$ & $0.860_{\pm 0.009}$ & $0.930_{\pm 0.060}$ \\
        \bottomrule
    \end{tabular}
\end{table}

\noindent\textit{(Q2) Does the reference-free stopping criterion end the scan early without degrading the image quality?} In Q1, we measured when each scan reaches the target quality. Checking this condition, however, requires the full-aperture image, so it cannot tell the robot when to stop at deployment. We therefore evaluate the reference-free stopping criterion of Sec.~\ref{sec:active}, which stops the scan once the IoU between consecutive foreground masks stays above $\tau=0.95$ for $N_{\mathrm{step}}=6$ consecutive steps. In each test episode of RL-Scan, we record the time at which the scan stops and compare the image at that time with the full-aperture image. In addition to SSIM and weighted Jaccard similarity, we report the mask IoU, i.e., the IoU between the foreground mask (Sec.~\ref{sec:pc}) at the stopping time and that of the full-aperture image. Among the three metrics, the mask IoU reflects the effect on the downstream task most directly, since the grasping pipeline builds the object point cloud from this mask.
Table~\ref{tab:stopping-criterion} compares our criterion with two references: \emph{Oracle Stop}, which stops RL-Scan at the time to target quality and thus requires the full-aperture image, and \emph{Full Scan}, which scans the entire aperture and bounds the scanning time. Note that Oracle Stop differs from \texttt{Greedy (Oracle)} in Q1: \texttt{Greedy (Oracle)} uses the full-aperture image to choose which patch to scan, whereas Oracle Stop follows the scanning order of RL-Scan and uses the full-aperture image only to decide when to stop. As a simple realizable alternative, we also include a \emph{fixed-coverage stop}, which ends every scan after the same number of patches (24, 28, or 32 of the 56). From Table~\ref{tab:stopping-criterion}, we make the following observations:
\begin{itemize}
    \item With our criterion, RL-Scan stops after 678\,s on average, $2.1\times$ faster than Full Scan (1394\,s) and only 66\,s later than Oracle Stop.
    \item Most importantly for the downstream task, the mask IoU is 0.954, even higher than that of Oracle Stop (0.930).
    \item A fixed scanning budget is a weaker alternative: at about the same scanning time (28 patches, 695\,s vs.\ 678\,s), it yields a lower mask IoU (0.932 vs.\ 0.954), and matching ours (0.953) requires 32 patches, i.e., 17\% more time (795\,s).
\end{itemize}

\subsection{Real-world Evaluation of \name}\label{sec:exp-robot}
We next evaluate \name\ end to end on a real robot, through 220 real-world retrieval trials.

\noindent\textbf{Experiment Setup.} We deploy \name\ on a Franka Research 3 robot arm with a wrist-mounted radar (Fig.~\ref{fig:hardware}(a)). In each trial, the target object is fully buried in a box of packing peanuts. The reach of the arm and other hardware constraints limit the aperture to 64\,cm $\times$ 32\,cm, half of the offline aperture. We partition it into an $H\times W = 1\times 28$ grid with the same patch size as in the offline experiments. We use the RL-Scan policy trained in Sec.~\ref{sec:offline} without retraining. Since the network takes a $2\times 28$ grid as input, the 28 reachable patches occupy the corresponding half of the grid, and the other 28 are excluded from the action set by masking out their logits; their entries in the scan mask $\mathbf{M}_t$ stay zero. The stopping criterion uses the same hyperparameters $\tau$ and $N_{\mathrm{step}}$ as in the offline experiments. 

We test 11 objects (Fig.~\ref{fig:objects}): eight household objects, namely a spam can (\#1), a chips can (\#2), a tuna fish can (\#3), a tomato soup can (\#4), a mustard bottle (\#5), a sugar box (\#6), a milk carton (\#7), and a ketchup bottle (\#8); and three objects 3D-printed with polylactic acid (PLA), namely a cube (\#9), an L-shaped block (\#10), and a T-shaped block (\#11). We choose these objects for three reasons: (i) their sizes are appropriate for our gripper to grasp; (ii) they test generalization to unseen objects, since \#1--\#6 are among the MITO objects used for training, whereas \#7--\#11 are unseen; and (iii) they are made of different materials (metal, plastic, cardboard, and mixed) and thus differ in radar reflectivity.

\noindent\textbf{Compared Methods.} We compare two methods that share the same grasping pipeline (OccGrasp) and differ only in how the mmWave measurements are acquired: (i) \texttt{Full Scan}, in which the entire aperture is scanned sequentially, as in prior work~\cite{dodds2025mito}; and (ii) \texttt{\name}, in which the aperture is scanned with RL-Scan until the stopping criterion is met.
Note that we do not include vision-based baselines: the target is fully buried, so a camera fails to observe it, and a vision-based method cannot retrieve it without first removing the packing peanuts.
Each object is tested in 10 trials with different position and orientation, for a total of 110 trials per method. The same object poses are used for both methods.
This design lets us answer both questions: the success rate of either method shows how well OccGrasp works (Q3), and the difference between the two methods shows the effect of selective scanning (Q4).

\noindent\textbf{Metrics.} We report the retrieval success rate and the scanning time, measured on the robot from the start of the scan until the robot finishes the last patch. Since our robot scans faster than the platform used to collect MITO, this time is not directly comparable with the simulated one in Sec.~\ref{sec:offline}. A trial is deemed successful if the object is lifted out of the box and held for 5\,s.

\noindent\textbf{Experiment Results.} Table~\ref{tab:on-robot-results} reports the retrieval success rate and the scanning time of both methods on every object, from which we answer Q3 and Q4.

\begin{table}[t]
    \centering
    \scriptsize
    \caption{Per-object results for through-occlusion retrieval on the real robot: retrieval success rate (\%) $\uparrow$ and scanning time (s) $\downarrow$ over 10 trials per object. Full Scan follows a fixed trajectory, so its scanning time is independent of the object and is reported once.}
    \label{tab:on-robot-results}
    \setlength{\tabcolsep}{1.6pt}
    \setlength{\aboverulesep}{0pt}\setlength{\belowrulesep}{0pt}
    \renewcommand{\arraystretch}{1.25}
    \begin{tabular}{@{}ll*{11}{c}@{\hspace{3pt}}|@{\hspace{3pt}}l@{}}
        \toprule
        Metric & Method & \#1 & \#2 & \#3 & \#4 & \#5 & \#6 & \#7 & \#8 & \#9 & \#10 & \#11 & Avg \\
        \midrule
        \multirow{2}{*}{\shortstack[l]{Success\\(\%)\,$\uparrow$}}
                  & Full Scan & 100 & 100 & 90  & 100 & 70 & 70 & 100 & 90 & 100 & 70 & 80 & 88.2 \\
        \cmidrule{2-14}
                  & \name     & 100 & 100 & 100 & 80  & 80 & 80 & 100 & 80 & 100 & 80 & 80 & 89.1 ($\uparrow$1\%) \\
        \midrule
        \multirow{2}{*}{\shortstack[l]{Time\\(s)\,$\downarrow$}}
                  & Full Scan & \multicolumn{11}{c@{\hspace{3pt}}|@{\hspace{3pt}}}{322} & 322 \\
        \cmidrule{2-14}
                  & \name     & 116 & 130 & 121 & 146 & 162 & 132 & 123 & 178 & 156 & 170 & 163 & 145 ($\downarrow$55\%) \\
        \bottomrule
    \end{tabular}
\end{table}

\noindent\textit{(Q3) Is OccGrasp effective in the real world?}
OccGrasp reliably retrieves fully occluded objects from the mmWave image alone. Over the two methods, it succeeds in 195 of 220 trials (88.6\%). It is not perfect, however, and we observe two main causes of failure: the object moves while the gripper approaches it through the packing peanuts, or a heavy object, such as the sugar box, slips from the gripper.

\noindent\textit{(Q4) Does \name\ scan efficiently in the real world without harming the retrieval success rate?}
\name\ matches the success rate of Full Scan  while halving the average scanning time.
The saving holds on both seen (\#1--\#6) and unseen (\#7--\#11) objects, and on every object \name\ finishes scanning in under 3\,min on average. Please see the supplementary video for a side-by-side comparison of Full Scan and \name.

\section{Conclusions}
We presented \name, which retrieves fully occluded objects with a wrist-mounted mmWave radar by combining RL-Scan, a selective scanning policy, with OccGrasp, a grasp planning pipeline for mmWave perception. In real-world robot experiments, \name\ matches the success rate of a full scan (about 90\%) while halving the scanning time.

\bibliographystyle{IEEEtran}
\bibliography{references}

\end{document}